\documentclass[manuscript,screen,nonacm]{acmart}
\usepackage{amsmath,amsfonts}
\usepackage{graphicx}
\usepackage{array,colortbl}
\definecolor{mygray}{gray}{.9}
\newcommand{\ie}{\mbox{\emph{i.e.}}}

\makeatletter
\newcommand{\thickhline}{%
  \noalign {\ifnum 0=`}\fi \hrule height 1pt
  \futurelet \reserved@a \@xhline
}
\makeatother

\setcopyright{none}
\acmDOI{}
\acmISBN{}
\authorsaddresses{}

\begin{document}

\title{Subject-Consistent Multi-Shot Video Generation via Condition Selection}

\author{Kaixin Shen}
\author{Ruijie Quan}
\author{Jun Xiao}
\authornote{Corresponding author. \href{mailto:junx@cs.zju.edu.cn}{junx@cs.zju.edu.cn}.}
\email{junx@cs.zju.edu.cn}
\author{Yi Yang}
\affiliation{%
  \institution{Zhejiang University}
  \city{Hangzhou}
  \state{Zhejiang}
  \country{China}
}

\renewcommand{\shortauthors}{K. Shen et al.}

\begin{abstract}
Autoregressive video generation has shown strong potential for long-form synthesis by propagating visual context across segments, improving temporal coherence and subject consistency. Yet inherited conditioning may also make generation overly conservative, weakening its responsiveness to shot-specific prompts in multi-shot videos. In subject-consistent multi-shot video generation, the foreground subject should remain stable across shots, whereas the scene and action should adapt to each shot-specific prompt. This creates a fundamental trade-off between subject consistency and shot-level prompt responsiveness.
To address this challenge, we propose \textbf{\texttt{CondiShot}}, a lightweight test-time condition selection framework for subject-consistent multi-shot video generation. \texttt{CondiShot} keeps the autoregressive video generator frozen and learns a lightweight policy to select among reference-derived and history-derived visual conditions, including the reference image embedding, the reference image latent, and historical latents from previous frames. The selector retains conditions useful for subject preservation while suppressing inherited conditions that conflict with the current prompt. To supervise policy learning, we introduce a \textbf{confidence-aware multi-dimensional reward} that decomposes generation quality into person presence, subject consistency, scene alignment, and action correctness, yielding distinct feedback for different failure modes. We further propose a \textbf{dual-channel adaptation} strategy that separates condition-selection learning from stochastic initialization management. The selection channel derives the policy-gradient signal from same-initialization mask comparisons, whereas the initialization channel uses average rewards under a shared mask set to maintain a dynamic initialization pool for final generation. By separating these two factors, the method reduces initialization-dependent reward variation during selector learning and mitigates the effect of unfavorable stochastic initializations on final generation.
By treating reference-derived and history-derived visual conditions as selectable variables rather than fixed inputs, \texttt{CondiShot} offers a lightweight and modular approach to controllable multi-shot video generation. Experiments demonstrate improved shot-level prompt alignment while preserving subject consistency, without fine-tuning the underlying video generator.
\end{abstract}



\maketitle

\section{Introduction}

Recent advances in video generation have substantially improved the realism, controllability, and temporal coherence of synthesized videos~\cite{videodiffusion,makeavideo,imagenvideo,cogvideo,videocrafter2,animatediff,svd,i2vgenxl}. Autoregressive video generation has emerged as a practical paradigm for long-form synthesis, in which each new segment is generated from previously observed visual context, such as reference images and historical frames from preceding segments~\cite{diffusionforcing,framepack,selfforcing,causalforcing}. Propagating such visual context across segments naturally promotes temporal continuity and subject stability, making these methods promising for story-driven video creation, character-centric generation, and other long-horizon applications~\cite{streamingt2v,seine,freenoise,storydiffusion}.

Existing autoregressive pipelines, however, often rely heavily on inherited visual conditions. Although such conditioning helps preserve appearance and motion continuity, it can make generation overly conservative: the model remains anchored to previously seen content and responds less effectively to shot-specific prompts. This limitation is particularly relevant to \textbf{subject-consistent multi-shot video generation}, which is related to recent studies on subject-consistent, personalized, and reference-based video generation~\cite{animateanyone,magicanimate,champ,musepose,storydiffusion,consisid,phantom}. In this task, the foreground subject is expected to remain stable across shots, while the surrounding scene and action should follow the prompt of each shot. The central challenge is thus to balance two competing requirements: \textbf{subject consistency}, \ie, preserving the identity and appearance of the foreground subject across shots, and \textbf{shot-level prompt responsiveness}, \ie, allowing each shot to follow its own scene and action description rather than merely inheriting the preceding visual context. Retaining more historical conditions favors subject preservation but can suppress scene transitions and action changes, whereas discarding them too aggressively improves prompt responsiveness at the risk of subject drift.

\begin{figure}[tbp]
  \centering
  \includegraphics[width=0.95\textwidth]{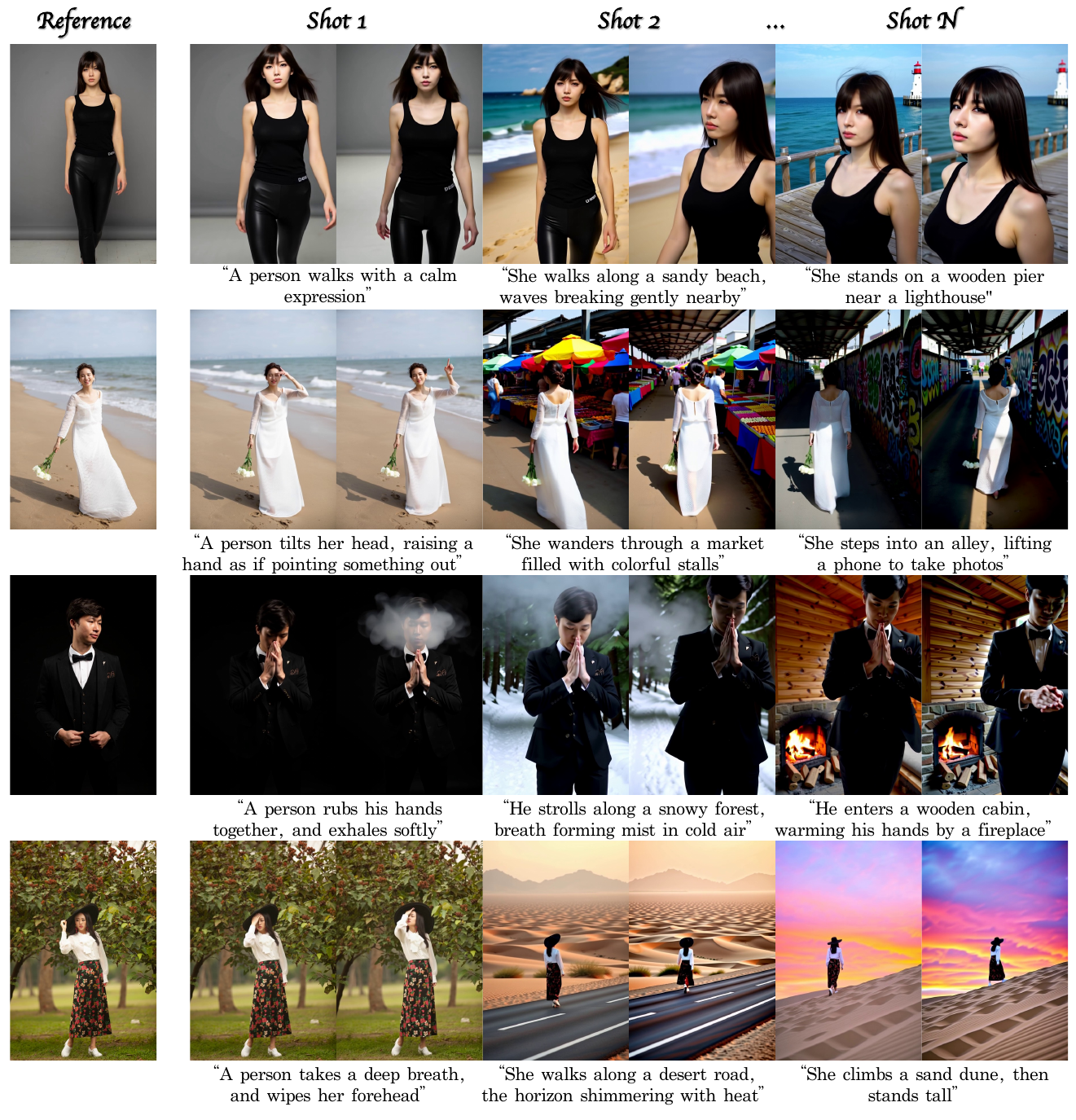}
  \caption{
  Results of \texttt{CondiShot}. \texttt{CondiShot} treats reference-derived and history-derived visual conditions as selectable variables and adaptively retains conditions useful for subject preservation while suppressing prompt-conflicting inherited conditions, enabling more balanced subject-consistent multi-shot generation.
  }
  \label{fig:first}
  \vspace{-10pt}
\end{figure}

We address this consistency--responsiveness trade-off from the perspective of \textbf{condition selection}. Our key observation is that inherited visual conditions affect next-shot generation in different ways. Some are beneficial for preserving the foreground subject, while others may carry visual information from the reference image or previous shots that conflicts with the current scene or action prompt. Rather than addressing the trade-off solely by strengthening inherited visual conditioning, we view it as a selective propagation problem: the model should retain conditions useful for subject preservation while suppressing those that interfere with prompt-driven scene and action changes. As illustrated in Fig.~\ref{fig:first}, selectively suppressing prompt-conflicting inherited cues facilitates scene transitions while preserving information useful for subject consistency.

Based on this insight, we propose \textbf{\texttt{CondiShot}}, a lightweight test-time condition selection framework for subject-consistent multi-shot video generation. Instead of retraining or fine-tuning the underlying autoregressive video generator, \texttt{CondiShot} keeps the generator frozen and learns a lightweight policy to select informative condition units from reference-derived conditions and historical latents extracted from previous frames. Specifically, the candidate conditions consist of the reference image embedding, the reference image latent, and, when available, historical latents from the preceding generated segment. The selector is optimized at test time using same-initialization relative rewards and applied deterministically for final generation. In this formulation, multi-shot generation becomes a test-time optimization problem over condition propagation, without modifying the video generator itself.

Optimizing such a selection policy at test time introduces two practical challenges. \textbf{First}, a single holistic reward is too coarse to faithfully capture the consistency--responsiveness trade-off. Poor generations may arise from different failure modes, including missing subjects, identity inconsistency, scene mismatch, or incorrect actions, and a single undifferentiated score provides limited guidance for condition selection. We therefore introduce a \textbf{confidence-aware multi-dimensional reward} that evaluates generated segments from four complementary aspects: person presence, subject consistency, scene alignment, and action correctness, while accounting for the evaluator's confidence in each judgment. \textbf{Second}, the observed generation quality depends jointly on the selected condition mask and the stochastic initialization of the frozen generator. Reward differences across candidates may consequently reflect both condition selection and initialization-induced variation. To disentangle these factors, we propose a \textbf{dual-channel adaptation} strategy. The selection channel compares condition masks under the same initialization to obtain a more consistent learning signal, whereas the initialization channel separately maintains higher-quality initializations for final generation.

We validate \texttt{CondiShot} on \textbf{PPR10K}~\cite{ppr10k} and \textbf{SHHQ-1.0}~\cite{styleganhuman}. Experimental results show that our method better balances subject consistency and shot-level prompt responsiveness than representative video-generation baselines, while maintaining competitive perceptual and temporal quality.

In summary, our contributions are threefold:
\begin{itemize}
\item We observe that excessive reliance on inherited visual conditions is an important factor behind weak shot-level responsiveness in autoregressive multi-shot generation. Accordingly, we formulate subject-consistent multi-shot generation as a selective condition propagation problem and propose \textbf{\texttt{CondiShot}}, a lightweight framework for balancing subject consistency and shot-level prompt responsiveness.
\item We develop a \textbf{confidence-aware multi-dimensional reward} that decomposes generation quality into person presence, subject consistency, scene alignment, and action correctness, offering fine-grained supervision for condition-selection policy learning.
\item We propose a \textbf{dual-channel adaptation} strategy that separates condition-selection learning from stochastic initialization management. The selection channel uses same-initialization comparisons to reduce initialization-dependent reward variation during selector learning, while the initialization channel evaluates initialization quality under a shared mask set and maintains a dynamic initialization pool for final generation.
\end{itemize}

\section{Related Work}
\label{sec:related_work}

\subsection{Video Generation and Long-Context Modeling}

Recent diffusion models have become the dominant backbone for visual generation, benefiting from denoising-based training, efficient sampling, classifier-free guidance, latent-space modeling, and scalable transformer architectures~\cite{ddpm,ddim,classifierfree,latentdiffusion,dit}. Building on these foundations, diffusion-based video generation models extend image generation to the temporal domain through spatio-temporal architectures, cascaded generation pipelines, latent video diffusion frameworks, and diffusion-transformer backbones~\cite{videodiffusion,makeavideo,imagenvideo,cogvideo,magicvideo,videoldm,modelscope,videocrafter,videocrafter2,animatediff,latte,lavie,svd,i2vgenxl,opensora,mora}. These approaches provide strong generative priors for text-to-video and image-to-video synthesis, but most are designed for relatively short clips and may suffer from temporal drift or limited controllability when directly extended to long-form generation.

To generate longer videos, recent studies have explored long-context and autoregressive generation. Some methods extend pretrained video diffusion models through temporal transition modeling, noise rescheduling, streaming inference, or training-free long-range sampling strategies~\cite{seine,freenoise,streamingt2v,fifodiffusion}. Another line of work formulates video generation as a sequential prediction problem, where future frames or segments are conditioned on previously generated visual context~\cite{diffusionforcing,framepack,selfforcing,causalforcing,videotetris}. Diffusion Forcing~\cite{diffusionforcing} connects next-token prediction with full-sequence diffusion, FramePack~\cite{framepack} compresses historical frame context for next-frame prediction, Self-Forcing~\cite{selfforcing} mitigates the train-test gap in autoregressive video diffusion, and Causal Forcing~\cite{causalforcing} further studies autoregressive diffusion distillation. Together, these methods demonstrate the importance of historical visual context for long video synthesis. Their primary focus, however, is on how to encode and exploit historical information more effectively. In subject-consistent multi-shot generation, such propagation may become overly conservative: historical conditions help preserve the foreground subject but can also bind the generator to previous scenes. Complementary to these efforts, our work examines which inherited conditions should influence the next shot.

\subsection{Subject-Consistent and Controllable Video Generation}

Subject-consistent generation aims to preserve the identity, appearance, or semantic attributes of a target subject across generated images or videos. In image generation, personalization and controllable synthesis methods inject subject-specific, structural, or visual conditions into diffusion models through textual embeddings, fine-tuning, adapters, image prompts, or external control branches~\cite{textualinversion,dreambooth,customdiffusion,controlnet,ipadapter}. These techniques establish important foundations for reference-based visual generation, while their extension to video introduces additional challenges in temporal consistency, motion plausibility, and identity preservation.

For video generation, one line of work focuses on animating a reference image according to driving videos, poses, or motion conditions~\cite{firstorder,monkeynet,thinplate,makeitmove,animateanyone,magicanimate,champ,musepose,pia,unianimate,magicpose}. These methods improve character fidelity by combining reference appearance with pose or motion guidance. Another line investigates open-domain subject-consistent, personalized, or story-level generation, where the target character or object should remain stable across varying generated content~\cite{storydiffusion,consisid,phantom,videobooth,customvideo,dreamvideo,videomage}. Controllable video generation methods additionally incorporate image, layout, depth, pose, motion, and other structured conditions to improve control over the generated results~\cite{videocomposer,controlavideo,dragvideo,gen1,rerender,tokenflow,flatten}. Collectively, these approaches highlight the importance of reference and control conditions for identity preservation and prompt following. Nevertheless, most existing methods primarily strengthen reference preservation or condition following, while the tension between subject preservation and prompt-driven scene transition is less explicitly addressed. In multi-shot generation, increasing the strength of reference or historical conditions may stabilize the foreground subject at the expense of new backgrounds and actions. \texttt{CondiShot} instead learns a lightweight selection policy that retains conditions useful for subject preservation while suppressing prompt-conflicting inherited cues.

\subsection{Reward-Guided Optimization}

Reward-based optimization has become an important tool for aligning generative models with human or model-based preferences. For visual generation, CLIP-based alignment~\cite{clip}, human-preference and model-based reward models~\cite{imageReward,hpsv2,visionreward,pickapic}, and visual quality metrics~\cite{fid,lpips} provide useful signals for semantic alignment, perceptual quality, and human preference. For video generation, FVD~\cite{fvd} is widely used to evaluate distribution-level quality, while VBench~\cite{vbench} and VBench++~\cite{vbenchpp} further decompose video quality into fine-grained dimensions such as subject consistency, motion smoothness, temporal flickering, and imaging quality.

Reinforcement learning and preference optimization further enable generative models to learn from scalar, preference-based, or model-based feedback. Diffusion-specific approaches, including DDPO~\cite{ddpo}, DPOK~\cite{dpok}, AlignProp~\cite{alignprop}, Diffusion-DPO~\cite{diffusiondpo}, and VideoDPO~\cite{videodpo}, explore reward- or preference-guided optimization for visual generation. Related policy and preference optimization methods such as PPO~\cite{ppo}, DPO~\cite{dpo}, and GRPO~\cite{deepseekmath} provide general tools for learning from reward or preference signals. Inspired by these works, we formulate condition selection as a lightweight policy optimization problem. Unlike generic visual reward models, our reward is tailored to subject-consistent multi-shot generation and explicitly decomposes generation quality into person presence, subject consistency, scene alignment, and action correctness. Our dual-channel adaptation further separates condition-selection learning from stochastic initialization management: same-initialization comparisons reduce initialization-dependent reward variation during selector learning, while the initialization channel independently manages stochastic generation variability.

\section{Method}
\label{sec:method}
\noindent\textbf{Problem Formulation.}
Given a shot-specific prompt $y$, a reference image $I^{\mathrm{ref}}$, and, when available, historical frames $F^{\mathrm{hist}}$ from the preceding generated segment, our goal is to generate the next video segment $S$ that preserves the foreground subject identity while adapting the scene content and action to the current prompt. These two objectives introduce an inherent tension. Propagating historical visual conditions supports subject consistency, but excessive reliance on previous content may anchor the generation to earlier scenes and weaken its response to the new prompt.

Let $\mathcal{G}$ denote a frozen autoregressive video generator. We formulate the next-shot generation process as
\begin{equation}
S=\mathcal{G}(y,\tilde{U};\xi),
\label{eq:problem_formulation}
\end{equation}
where $\tilde{U}$ denotes the selected visual conditions used by the generator, and $\xi$ denotes its stochastic initialization. The candidate condition set $U$ consists of the reference image embedding, the reference image latent, and historical latents from previous frames. We learn a prompt-adaptive condition selection policy $\pi_{\theta}$ to select $\tilde{U}$ from $U$, as detailed in Sec.~\ref{sec:condition_selection}.

\begin{figure}[tbp]
  \centering
  \includegraphics[width=1.0\textwidth]{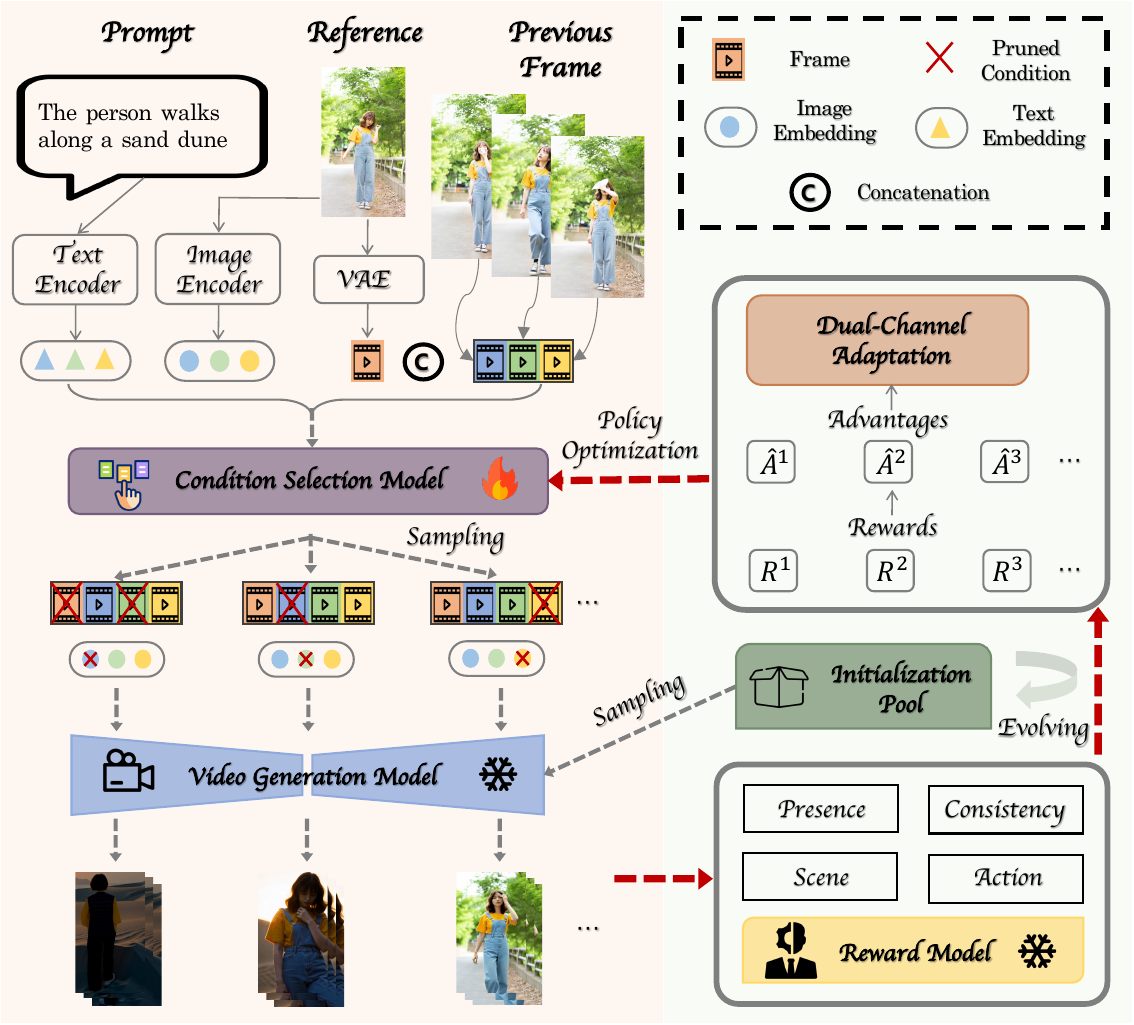}
  \caption{
  Overview of \texttt{CondiShot}. Given a reference image, a shot-specific prompt, and historical context when available, we construct selectable visual conditions and use a lightweight policy to propagate informative conditions to the frozen video generator. During test-time adaptation, a confidence-aware multi-dimensional reward supervises condition selection, while same-initialization comparisons guide selector learning and a separate initialization channel manages stochastic generation quality.
  }
  \label{fig:method_overview}
  \vspace{-10pt}
\end{figure}

\noindent\textbf{Method Overview.}
As shown in Fig.~\ref{fig:method_overview}, \texttt{CondiShot} consists of three components: prompt-adaptive condition selection, confidence-aware multi-dimensional reward evaluation, and dual-channel test-time adaptation. The selector determines which reference-derived and history-derived conditions are propagated to the frozen generator. Reward feedback guides selector adaptation, while the dual-channel strategy separates condition-selection learning from stochastic initialization management.

\subsection{Condition Selection Policy}
\label{sec:condition_selection}
Inherited visual conditions affect the current shot differently: some help preserve the foreground subject, whereas others may carry information from the reference image or previous shots that conflicts with the current prompt. Treating all inherited conditions equally makes generation overly conservative. We therefore introduce a prompt-adaptive condition selection policy that determines which reference-derived and history-derived conditions should be propagated for each shot.

\noindent\textbf{Visual Condition Space.}
We construct the candidate condition set from three types of visual conditions: the reference image embedding, the reference image latent, and historical latents extracted from previous frames in the preceding generated segment. The reference image embedding captures global semantic appearance information, whereas the reference image latent preserves spatial visual details of the subject. Historical latents carry autoregressive context from previous frames and support temporal continuity across shots. We organize these conditions into a set of selectable units $U=\{u_n\}_{n=1}^{N}$, treating the reference image embedding, the reference image latent, and each historical-frame latent block as individual condition units. The resulting selection mask is applied to the corresponding inputs of the frozen generator without altering its original conditioning interface.

\noindent\textbf{Prompt-Adaptive Selection.}
Given the candidate condition set $U$ and the prompt embedding $e^{\mathrm{text}}=\mathcal{E}_{\mathrm{text}}(y)$, the condition selection policy $\pi_{\theta}$ predicts a retention probability for each condition unit:
\begin{equation}
p_n=\pi_{\theta}(m_n=1 \mid U,e^{\mathrm{text}},n),
\qquad n=1,\dots,N,
\label{eq:retention_prob}
\end{equation}
where $m_n\in\{0,1\}$ indicates whether the $n$-th condition unit is retained. During test-time optimization, the retention decisions are sampled independently from their Bernoulli distributions to form a binary selection mask $M=\{m_n\}_{n=1}^{N}$. The selected conditions are given by $\tilde{U}=M\odot U$, with each $m_n$ controlling whether the corresponding condition unit is propagated to the frozen generator.
The frozen generator then produces a candidate video segment:
\begin{equation}
\hat{S}=\mathcal{G}(y,M\odot U;\xi).
\label{eq:candidate_generation}
\end{equation}
Sampling different masks exposes the selector to alternative condition combinations during test-time adaptation.
After adaptation, deterministic selection is performed by thresholding the retention probabilities:
\begin{equation}
m_n^*=\mathbb{I}[p_n>\gamma],
\label{eq:deterministic_mask}
\end{equation}
where $\gamma$ is a hyperparameter. We denote the resulting deterministic selection mask by $M^*$. This removes mask-sampling randomness from final generation while retaining the selection preference learned during test-time adaptation.

\subsection{Confidence-Aware Multi-dimensional Reward}
\label{sec:reward}

The condition selector requires feedback on whether a sampled selection improves the generated segment. A single holistic judgment, however, cannot adequately capture the different aspects of subject-consistent multi-shot generation. A generated segment may preserve the foreground person but fail to follow the new scene prompt, or match the scene description while losing the subject identity. These failure cases reflect different aspects of generation quality and should yield different supervision signals for condition selection.

We therefore evaluate each generated segment along four dimensions: \emph{person presence}, \emph{subject consistency}, \emph{scene alignment}, and \emph{action correctness}. Together, they capture the core requirements of the task: the person should appear in the generated segment, remain consistent with the reference identity, be placed in the prompt-specified scene, and perform the described action.

A straightforward approach is to query an MLLM with binary yes/no questions and convert the decoded answers into rewards. Hard binary feedback, however, discards information about the strength of the evaluator's yes/no preference. Some judgments show a clear preference, whereas others lie close to the decision boundary. This distinction matters during test-time policy optimization, since noisy or ambiguous rewards may lead to unstable updates. We therefore convert the yes/no logits into a normalized signed score that captures both the judgment direction and the strength of the preference.

We query the MLLM once for each generated segment using a structured prompt containing the four evaluation questions, and extract the yes/no logits at the answer position corresponding to each dimension. For each dimension $m\in\{\mathrm{pre},\mathrm{con},\mathrm{sce},\mathrm{act}\}$, let $(\ell^{m}_{\mathrm{yes}},\, \ell^{m}_{\mathrm{no}})$ denote the logits assigned by the MLLM to the \texttt{yes} and \texttt{no} tokens. We compute the normalized yes/no probabilities as
\begin{equation}
(P^{m}_{\mathrm{yes}}, P^{m}_{\mathrm{no}})
=
\mathrm{softmax}(\ell^{m}_{\mathrm{yes}}, \ell^{m}_{\mathrm{no}}),
\label{eq:yes_no_prob}
\end{equation}
where the softmax is applied only over the two candidate answers. We then define the confidence-aware signed score as
\begin{equation}
s_m = P^{m}_{\mathrm{yes}} - P^{m}_{\mathrm{no}}.
\label{eq:signed_confidence}
\end{equation}
The sign of $s_m$ represents the yes/no preference, while its magnitude serves as a soft confidence signal. A large yes--no logit margin produces a score close to $1$ or $-1$, whereas ambiguous responses with similar logits yield scores near $0$.
The final reward is computed as
\begin{equation}
R(\hat{S},y,I^{\mathrm{ref}})
=
\sum_{m\in\{\mathrm{pre},\mathrm{con},\mathrm{sce},\mathrm{act}\}}
\alpha_m s_m,
\label{eq:reward_final}
\end{equation}
where $\alpha_m$ is the weight of each dimension.

This reward offers structured supervision for condition selection. The multi-dimensional decomposition separates different failure modes, while the signed score reduces the contribution of judgments with weak yes/no preference. Ambiguous evaluations therefore exert less influence on the policy update during test-time adaptation.

\subsection{Dual-Channel Adaptation}
\label{sec:dual_channel}

The condition selector is optimized at test time while the video generator remains frozen. Directly using raw rewards for selector learning is sensitive to the generator's stochastic initialization, because the observed reward depends jointly on the selected condition mask and the initialization. Even under the same selected conditions, different initializations may yield segments of different quality; comparing different masks under a shared initialization provides a more consistent basis for evaluating condition selection.

To address this issue, we adopt a dual-channel adaptation strategy that separates condition-selection learning from initialization management. The selection channel compares different condition masks under the same initialization to obtain the policy-gradient signal, whereas the initialization channel evaluates generation quality across different initializations and maintains a dynamic initialization pool. At adaptation round $t$, we maintain an initialization pool $\mathcal{Z}_t=\{\xi_t^q\}_{q=1}^{Q}$, where $Q$ is the pool size. We sample $K$ condition masks from the current selection policy and evaluate the same mask set under each initialization in the pool:
\begin{equation}
\hat{S}^{q,k}
=
\mathcal{G}(y,M^{k}\odot U;\xi_t^q),
\qquad
R^{q,k}=R(\hat{S}^{q,k},y,I^{\mathrm{ref}}),
\label{eq:reward_matrix}
\end{equation}
where $q=1,\dots,Q$ and $k=1,\dots,K$.

\noindent\textbf{Condition-Selection Advantage.}
The selection channel estimates the relative quality of different condition selections under the same initialization. Because all $K$ candidates generated with $\xi_t^q$ share the same stochastic initialization, differences in their rewards provide a more consistent basis for comparing condition masks and reduce variation introduced by different initializations. We define the condition-selection advantage as
\begin{equation}
A_{\mathrm{sel}}^{q,k}
=
\frac{R^{q,k}-\mu^q}{\max(\sigma^q,\tau)},
\label{eq:mask_advantage}
\end{equation}
where $\mu^q$ and $\sigma^q$ are the mean and standard deviation of $\{R^{q,k}\}_{k=1}^{K}$, and $\tau$ prevents unstable normalization when the within-initialization reward variance is small. This advantage favors condition selections that outperform alternative masks under the same initialization, thereby reducing the influence of initialization-dependent reward variation on selector learning.

\noindent\textbf{Policy Optimization.}
Given the condition-selection advantages, we update the stochastic selector using a policy-gradient objective. Since condition decisions are sampled independently from Bernoulli distributions, the probability of a sampled mask $M^k=\{m_n^k\}_{n=1}^{N}$ is
\begin{equation}
\pi_{\theta}(M^k\mid U,e^{\mathrm{text}})
=
\prod_{n=1}^{N}
p_n^{m_n^k}
(1-p_n)^{1-m_n^k}.
\label{eq:mask_probability}
\end{equation}
We optimize the selector with
\begin{equation}
\mathcal{L}_{\mathrm{sel}}(\theta)
=
-\frac{1}{QK}
\sum_{q=1}^{Q}\sum_{k=1}^{K}
A_{\mathrm{sel}}^{q,k}
\log \pi_{\theta}(M^k\mid U,e^{\mathrm{text}}).
\label{eq:selector_objective}
\end{equation}
Minimizing this objective increases the probability of condition masks with higher relative rewards while decreasing that of less effective selections.

\noindent\textbf{Dynamic Initialization Pool.}
The initialization channel estimates the overall generation quality associated with each initialization. Since the quality of an individual generation also depends on the selected condition mask, evaluating an initialization with only one mask may provide an unreliable estimate. We therefore evaluate each initialization over the shared set of $K$ condition masks and compute its average reward:
\begin{equation}
\bar{R}_t^q
=
\frac{1}{K}\sum_{k=1}^{K}R^{q,k}.
\label{eq:init_score}
\end{equation}
The initialization pool is dynamically updated according to these scores, retaining higher-quality initializations and replacing lower-quality ones with newly sampled alternatives.
Following adaptation, the selector produces a deterministic selection mask $M^*$ according to Eq.~\ref{eq:deterministic_mask}. For final generation, we re-evaluate the retained initializations under $M^*$ and select the initialization with the highest reward:
\begin{equation}
\xi^*
=
\arg\max_{\xi\in\mathcal{Z}_T}
R\big(\mathcal{G}(y,M^*\odot U;\xi),y,I^{\mathrm{ref}}\big).
\label{eq:best_init}
\end{equation}
The final video segment is generated as
\begin{equation}
S^*
=
\mathcal{G}(y,M^*\odot U;\xi^*).
\label{eq:final_generation}
\end{equation}

\section{Experiments}
\label{experiments}

\subsection{Datasets}
We conduct experiments using images sampled from two public human image datasets: PPR10K~\cite{ppr10k} and SHHQ-1.0~\cite{styleganhuman}.
\textbf{(1) PPR10K~\cite{ppr10k}.}
PPR10K is a large-scale portrait photo retouching dataset containing 1,681 groups and 11,161 high-quality portrait photos.
\textbf{(2) SHHQ-1.0~\cite{styleganhuman}.}
SHHQ-1.0 is a large-scale human image dataset for high-quality human synthesis, covering diverse human poses, appearances, and clothing textures.
We choose these datasets for their diverse, high-quality human-centric reference images, which enable reliable evaluation of subject preservation under prompt-driven scene and action changes. For evaluation, we sample 200 reference images in total, with 100 images from each dataset. Each reference image is paired with a sequence of three shot-specific prompts, forming a multi-shot generation task in which the foreground person should remain consistent while the scene content and action change across shots. All methods use the same reference--prompt sequences.

\subsection{Evaluation Metrics}
\label{sec:metrics}
We evaluate generated videos in terms of both general video quality and shot-level prompt alignment. Following VBench~\cite{vbench,vbenchpp}, we report six video-quality sub-metrics, computed at the segment level and averaged across all generated shots. CLIP similarity~\cite{clip} is additionally used to measure semantic alignment between each generated video segment and its corresponding shot-specific prompt.

\noindent\textbf{VBench~\cite{vbench,vbenchpp}.}
VBench evaluates video generation quality along multiple disentangled dimensions. We report six sub-metrics: \textit{I2V Subject}, \textit{Subject Consistency}, \textit{Background Consistency}, \textit{Motion Smoothness}, \textit{Aesthetic Quality}, and \textit{Imaging Quality}. Together, they cover subject preservation, temporal stability, background coherence, and visual quality. Although our task requires scene changes across shots, \textit{Background Consistency} measures background coherence within each generated segment rather than whether the background remains unchanged across different shots.

\noindent\textbf{CLIP~\cite{clip}.}
We use CLIP similarity to assess alignment between each generated video segment and its corresponding shot-specific prompt. For each segment, we sample eight frames and compute the cosine similarity between the CLIP image feature of each sampled frame and the CLIP text feature of the prompt. The final CLIP score is averaged over the sampled frames and test cases.

\subsection{Implementation Details}
\label{sec:implementation}

\begin{figure}[tbp]
  \centering
  \includegraphics[width=0.8\textwidth]{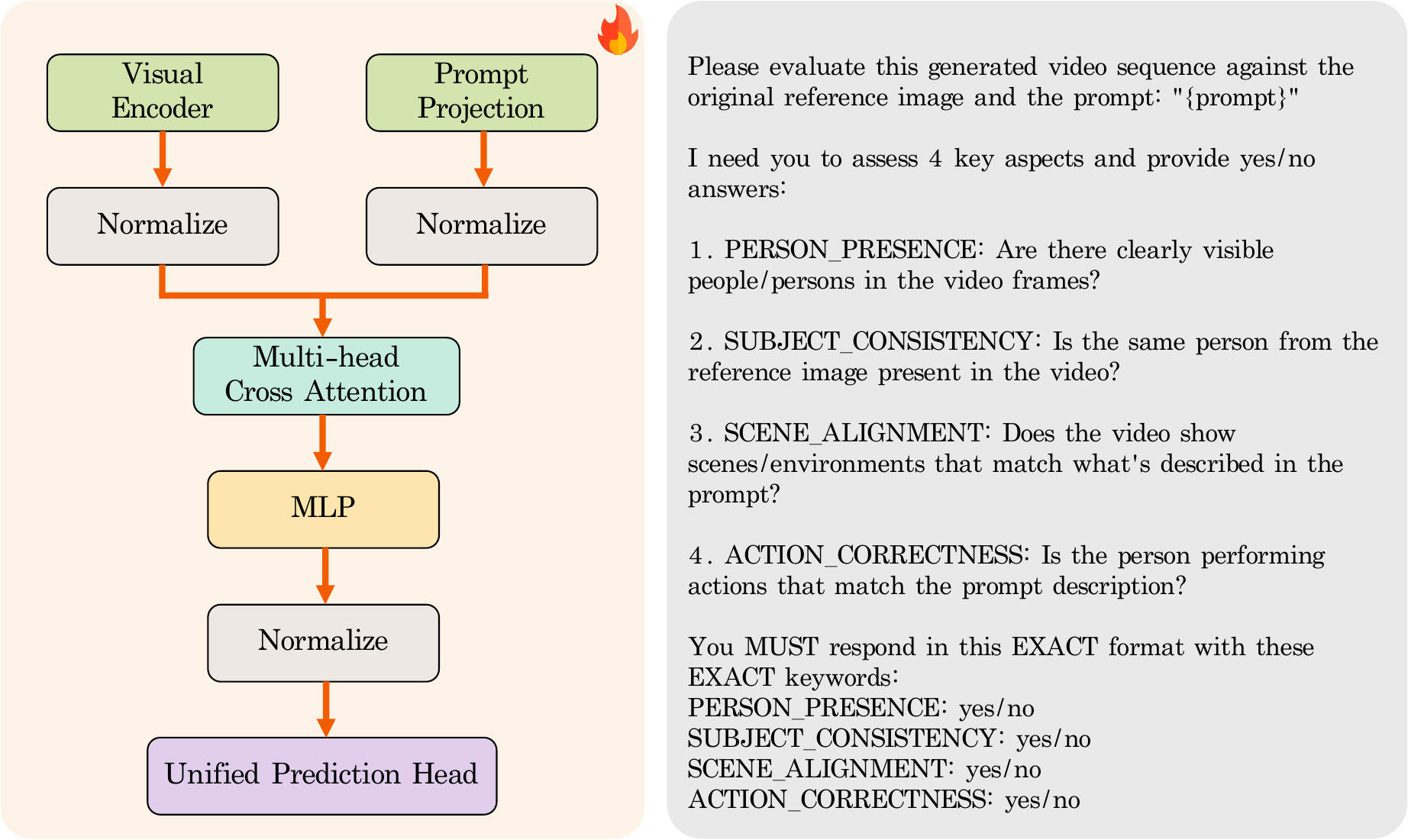}
  \caption{
  Implementation overview of the condition selector and MLLM-based reward evaluation.
  The left part shows the lightweight condition selector, where reference-derived and history-derived condition features are encoded, projected, and normalized for condition selection, and then fused with the prompt representation through multi-head cross-attention before a unified prediction head estimates their retention probabilities.
  The right part shows the prompt template used for MLLM evaluation, which asks four yes/no questions corresponding to person presence, subject consistency, scene alignment, and action correctness.
  }
  \label{fig:condition_selector_prompt}
  \vspace{-10pt}
\end{figure}

\noindent\textbf{Experimental Setup.}
Our framework follows a test-time adaptation pipeline. We use FramePack~\cite{framepack} as the frozen autoregressive video generator and optimize only the lightweight condition selector. The selector is initialized once at the beginning of each test sequence and remains under continuous optimization throughout the sequence. Before generating each segment, we update the selector using sampled candidate generations and reward feedback. For the first segment, the selector operates on the reference image embedding and reference image latent. For subsequent segments, historical latents extracted from previous frames in the preceding generated segment are additionally included. After adaptation, we perform deterministic condition selection and generate the final segment for the current shot. The updated selector is retained for subsequent shots and reset only when processing a new sequence. All experiments are conducted on a single NVIDIA A100 GPU with 80 GB of memory.

During test-time adaptation, the selector samples binary condition masks using Bernoulli sampling.
After adaptation, deterministic selection is performed by thresholding the retention probabilities with $\gamma=0.5$.
The selector is implemented as a lightweight policy network, as illustrated in Fig.~\ref{fig:condition_selector_prompt}.
For each shot, we adapt the selector for 10 test-time optimization iterations using AdamW with a learning rate of $1\times10^{-4}$. At each iteration, we maintain 3 stochastic initializations and sample 5 condition masks. We set the normalization floor in Eq.~\ref{eq:mask_advantage} to $\tau=0.3$. The video generator remains frozen throughout adaptation and inference.

\noindent\textbf{Reward Evaluation.}
We use Qwen2.5-VL-7B-Instruct as the MLLM evaluator for test-time reward computation. For each generated candidate segment, six frames are uniformly sampled from the video and provided to the evaluator together with the reference image and shot-specific prompt. The evaluator answers four structured yes/no questions corresponding to person presence, subject consistency, scene alignment, and action correctness in a single response. We extract the \texttt{yes} and \texttt{no} logits at the answer position of each dimension and use them to compute the confidence-aware multi-dimensional reward described in Sec.~\ref{sec:reward}.
All four dimensions receive equal weights in our experiments. The prompt template for MLLM-based evaluation is shown in Fig.~\ref{fig:condition_selector_prompt}.

\noindent\textbf{Baselines.}
We compare \texttt{CondiShot} with three representative baselines: Causal Forcing~\cite{causalforcing}, FramePack~\cite{framepack}, and SkyReels~\cite{chen2025skyreels}. FramePack serves as the frozen generation backbone of \texttt{CondiShot}; its original inference pipeline therefore provides the most direct backbone-level comparison for assessing the overall effect of our test-time adaptation framework. To further separate the contribution of learned condition selection from that of initialization management, we include a dedicated w/o Condition Selection variant in the diagnostic experiments. Causal Forcing represents sequential video-generation methods, while SkyReels provides an additional strong baseline based on a different generation framework. All methods are evaluated on the same reference--prompt sequences using the same evaluation metrics.

\begin{figure}[tbp]
  \centering
  \includegraphics[width=0.7\textwidth]{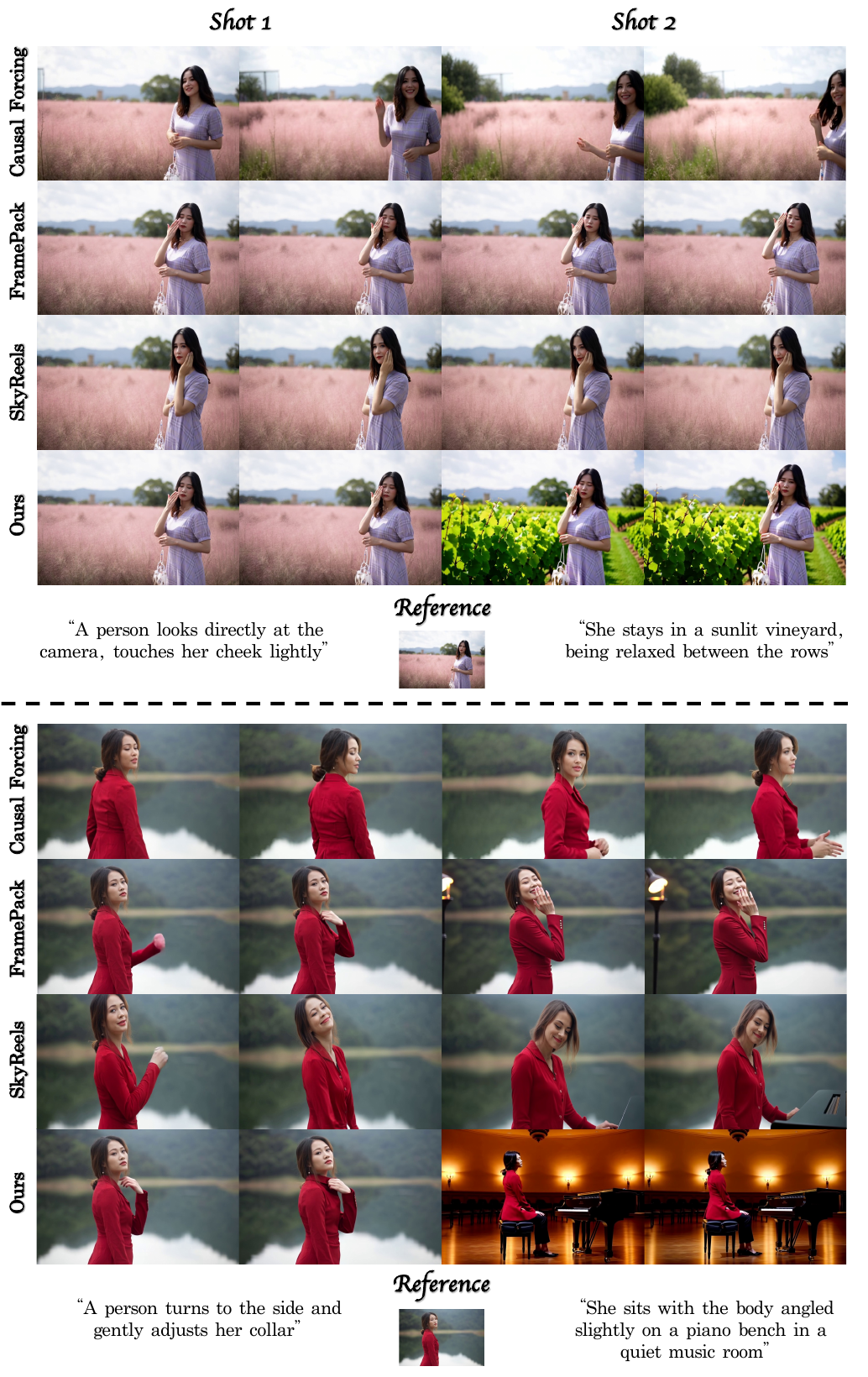}
  \caption{
Qualitative comparisons with baseline methods.
In both the vineyard and music-room examples, \texttt{CondiShot} better follows the requested scene transitions while preserving a consistent foreground subject across shots
(\S\ref{sec:comparison}).
}
  \label{fig:comparison}
  \vspace{-10pt}
\end{figure}

\begin{table}[t]
    \caption{Quantitative comparison with representative video-generation baselines.}
	\fontsize{5.5}{7}\selectfont
	\resizebox{1.0\textwidth}{!}{
        \setlength\tabcolsep{2pt}
		\renewcommand\arraystretch{1.0}
    		\begin{tabular}{m{1.6cm}<{\raggedright} | m{1.0cm}<{\centering} || m{1.0cm}<{\centering} | m{1.08cm}<{\centering} | m{1.08cm}<{\centering} | m{1.0cm}<{\centering} | m{1.0cm}<{\centering} | m{1.0cm}<{\centering} }
    		\hline\thickhline
            \rowcolor{mygray}
             Method & CLIP$\uparrow$ & I2V Subject$\uparrow$ & Subject Consistency$\uparrow$ & Background Consistency$\uparrow$ & Motion Smoothness$\uparrow$ & Aesthetic Quality$\uparrow$ & Imaging Quality$\uparrow$ \\
    			\hline\hline
    	 Causal Forcing~\cite{causalforcing} & 0.155 & 0.861 & 0.950 & 0.927 & 0.988 & 0.595 & 0.679  \\
            FramePack~\cite{framepack} & 0.177 & 0.933 & 0.919 & 0.904 & 0.995 & 0.676 & 0.697 \\
            SkyReels~\cite{chen2025skyreels} & 0.175 & 0.914 & 0.928 & 0.909 & 0.995 & 0.650 & \textbf{0.730} \\
            \textbf{Ours} & \textbf{0.229} & \textbf{0.962} & \textbf{0.951}& \textbf{0.952} & \textbf{0.996} & \textbf{0.683} & 0.715 \\
			\hline
    		\end{tabular}
	}
	\label{tab:baseline}
 \vspace{-5pt}
\end{table}

\subsection{Comparisons}
\label{sec:comparison}

\subsubsection{Qualitative Comparisons}

Fig.~\ref{fig:comparison} compares \texttt{CondiShot} with Causal Forcing, FramePack, and SkyReels, focusing on whether each method preserves the foreground subject while adapting the scene and action to each new shot. Causal Forcing and FramePack tend to retain substantial visual content from the preceding shot. In the vineyard example, much of the pink flower-field background remains instead of transitioning to the requested vineyard. The same pattern appears in the music-room example, where the preceding lakeside environment is still visible. Since FramePack serves as the frozen backbone of \texttt{CondiShot}, its comparison with our method shows that the improvement does not arise solely from the underlying generator.

SkyReels produces strong visual quality but also exhibits incomplete scene transitions. Its vineyard result retains content from the preceding flower field, while the music-room example introduces piano-related content but leaves a substantial portion of the lakeside background unchanged. By contrast, \texttt{CondiShot} follows the requested vineyard and indoor piano-room scenes more closely while maintaining a consistent foreground subject. The comparison shows that prompt-adaptive condition selection can suppress inherited information that conflicts with the current prompt while retaining conditions useful for subject preservation.

\subsubsection{Quantitative Analysis}

Tab.~\ref{tab:baseline} reports the quantitative comparison. \texttt{CondiShot} achieves the best result on six of the seven reported metrics. For prompt following, its CLIP score reaches \textbf{0.229}, compared with 0.155, 0.177, and 0.175 for Causal Forcing, FramePack, and SkyReels, respectively, reflecting stronger shot-level prompt alignment. Subject preservation remains strong: our method obtains the highest I2V Subject score of \textbf{0.962} and Subject Consistency score of \textbf{0.951}. It also achieves the highest Background Consistency of \textbf{0.952} and Motion Smoothness of \textbf{0.996}, indicating that improved shot-specific adaptation does not come at the expense of foreground identity or within-shot stability.

For perceptual quality, \texttt{CondiShot} achieves the highest Aesthetic Quality of \textbf{0.683}, whereas SkyReels obtains the highest Imaging Quality of \textbf{0.730}, compared with 0.715 for ours. This difference also shows that strong low-level imaging quality alone does not ensure successful multi-shot adaptation. Taken together, the results show that \texttt{CondiShot} maintains a favorable balance among shot-specific prompt alignment, subject preservation, background coherence, temporal smoothness, and visual quality.

\subsection{Diagnostic Experiments}
\label{sec:ablation}

\begin{figure}[tbp]
  \centering
  \includegraphics[width=1.0\textwidth]{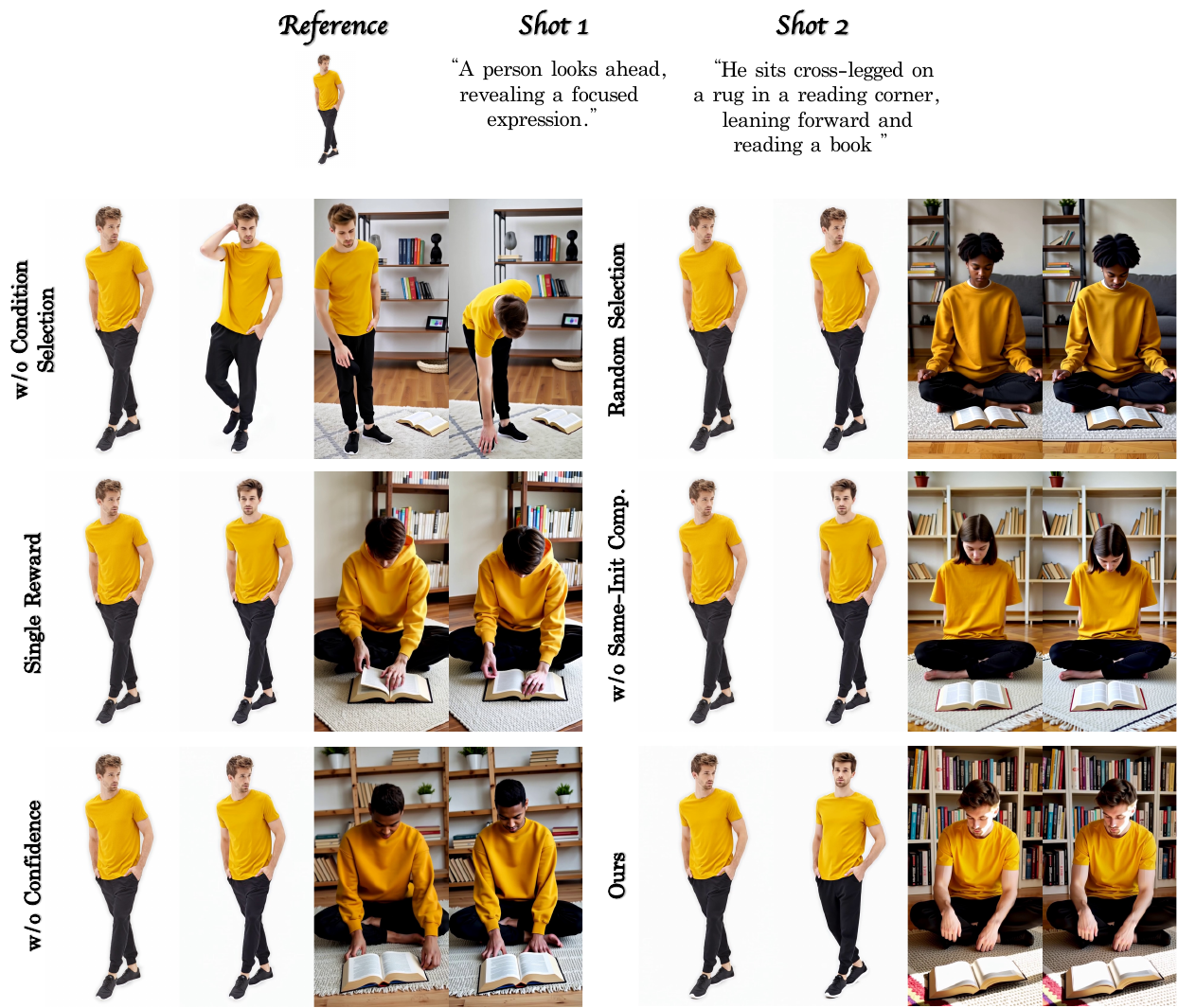}
  \caption{
Qualitative results of diagnostic experiments on condition selection, reward design, and same-initialization comparison.
The full model better balances subject preservation and shot-specific generation
(\S\ref{sec:ablation}).
}
  \label{fig:ablation}
  \vspace{-10pt}
\end{figure}

We conduct five diagnostic variants to examine the main components of \texttt{CondiShot}. For condition selection, \textbf{w/o Condition Selection} removes the learned selector and retains all reference-derived and historical conditions while preserving the initialization-management component. \textbf{Random Selection} instead retains condition units randomly rather than using the learned prompt-adaptive selector. For reward design, \textbf{Single Reward} replaces the four-dimensional MLLM evaluation with a single holistic MLLM judgment while keeping the same confidence-aware scoring scheme, whereas \textbf{w/o Confidence} retains the decomposed reward but replaces confidence-aware scores with hard binary feedback. Finally, \textbf{w/o Same-Init Comp.} removes same-initialization comparison by normalizing over all initialization-mask pairs in the current adaptation round. Initialization-dependent reward variation can therefore directly enter the selector's learning signal. The results are shown in Tab.~\ref{tab:ablation} and Fig.~\ref{fig:ablation}.

\subsubsection{Quantitative Analysis}

\noindent\textbf{Condition Selection.}
The original FramePack inference achieves a CLIP score of 0.177, while w/o Condition Selection reaches 0.208 by retaining the initialization-management component but propagating all reference-derived and historical conditions. This improvement indicates that initialization management contributes to the overall gain of \texttt{CondiShot}. On top of this component, learned condition selection further increases CLIP from 0.208 to \textbf{0.229}, while I2V Subject also improves from 0.955 to \textbf{0.962}. This comparison isolates the additional benefit of prompt-adaptive condition selection rather than attributing the entire improvement over FramePack to the selector. Random Selection reduces CLIP to 0.199 and I2V Subject to 0.941, further showing that the gain does not arise from simply dropping conditions, but from learning which conditions should be retained for the current prompt.

\begin{table}[t]
    \caption{
     Quantitative results of diagnostic experiments.
     We ablate learned condition selection, multi-dimensional reward decomposition, confidence-aware scoring, and same-initialization comparison.}

	\fontsize{5.5}{7}\selectfont
	\resizebox{1.0\textwidth}{!}{
        \setlength\tabcolsep{2pt}
		\renewcommand\arraystretch{1.0}
    		\begin{tabular}{m{1.8cm}<{\raggedright} | m{0.8 cm}<{\centering} || m{1.0cm}<{\centering} | m{1.08cm}<{\centering} | m{1.08cm}<{\centering} | m{1.0cm}<{\centering} | m{1.0cm}<{\centering} | m{1.0cm}<{\centering} }
    		\hline\thickhline
            \rowcolor{mygray}
             Method & CLIP$\uparrow$ & I2V Subject$\uparrow$ & Subject Consistency$\uparrow$ & Background Consistency$\uparrow$ & Motion Smoothness$\uparrow$ & Aesthetic Quality$\uparrow$ & Imaging Quality$\uparrow$ \\
    			\hline\hline
    	    w/o Cond. Selection & 0.208 & 0.955 & 0.945 & 0.939 & 0.993 & 0.672 & 0.700 \\
            Random Selection        & 0.199 & 0.941 & 0.940 & 0.935 & 0.989 & 0.661 & 0.688 \\
            Single Reward           & 0.194 & 0.917 & 0.938 & 0.937 & 0.984 & 0.633 & 0.681 \\
            w/o Same-Init Comp.       & 0.201 & 0.953 & 0.942 & 0.936 & 0.985 & 0.679 & 0.694 \\
            w/o Confidence          & 0.205 & 0.948 & 0.944 & 0.944 & 0.995 & 0.674 & 0.692 \\
            \textbf{Ours} & \textbf{0.229} & \textbf{0.962} & \textbf{0.951}& \textbf{0.952} & \textbf{0.996} & \textbf{0.683} & \textbf{0.715} \\
			\hline
    		\end{tabular}
	}
	\label{tab:ablation}
 \vspace{-5pt}
\end{table}

\noindent\textbf{Reward Design.}
Single Reward causes substantial degradation across several metrics, with CLIP, I2V Subject, Aesthetic Quality, and Imaging Quality decreasing to 0.194, 0.917, 0.633, and 0.681, respectively. The drop highlights the benefit of evaluating person presence, subject consistency, scene alignment, and action correctness separately. The w/o Confidence variant performs better than Single Reward but still consistently underperforms the full model. Confidence-aware scores thus provide more informative supervision than hard binary feedback, particularly for ambiguous candidate generations.

\noindent\textbf{Same-Initialization Comparison.}
The w/o Same-Init Comp. variant retains a relatively high I2V Subject score of 0.953, but its CLIP, Background Consistency, Motion Smoothness, and Imaging Quality decrease to 0.201, 0.936, 0.985, and 0.694, respectively. Without within-initialization reward comparison, initialization-dependent reward shifts become mixed with the selector's learning signal. Together, these diagnostic variants show complementary contributions from learned condition selection, the confidence-aware multi-dimensional reward, and same-initialization comparison.

\subsubsection{Qualitative Analysis}

Fig.~\ref{fig:ablation} further illustrates the differences among the diagnostic variants. Without Condition Selection, the reference appearance is largely retained, but the requested cross-legged reading pose and scene transition are not stably achieved. Random Selection produces the target reading scene more successfully but introduces substantial identity drift, illustrating that randomly dropping conditions cannot reliably preserve identity-relevant information. Single Reward and w/o Confidence both capture the overall reading action, yet exhibit different degrees of drift in subject appearance, body details, or interaction with the book. This behavior agrees with the quantitative results: decomposed, confidence-aware feedback provides more precise supervision than coarse or purely binary judgments.

The w/o Same-Init Comp. variant similarly captures the general target pose but exhibits noticeable identity variation, consistent with the degradation observed after removing same-initialization comparison. In contrast, the full model better preserves the reference identity and yellow clothing while generating the requested bookshelf, book, and cross-legged reading configuration. The qualitative comparison further demonstrates the complementary roles of learned condition selection, the confidence-aware multi-dimensional reward, and same-initialization comparison in subject preservation and shot-specific adaptation.

\section{Conclusion}
\label{conclusion}
We introduce \texttt{CondiShot}, a lightweight test-time condition selection framework for subject-consistent multi-shot video generation. By treating reference-derived and history-derived visual conditions as selectable variables rather than fixed inputs, the framework adapts condition propagation to each shot while keeping the underlying autoregressive generator frozen. Selector optimization is guided by a confidence-aware multi-dimensional reward over person presence, subject consistency, scene alignment, and action correctness. Dual-channel adaptation further separates condition-selection learning from stochastic initialization management, reducing initialization-dependent variation during test-time optimization. Experiments on PPR10K and SHHQ-1.0 show improved shot-level prompt responsiveness while preserving subject consistency and maintaining strong temporal and perceptual quality. These results highlight the value of adaptive condition selection for controllable multi-shot video generation.

\section{Broader Impacts}

\texttt{CondiShot} improves subject-consistent multi-shot video generation by adaptively selecting visual conditions from reference and historical frames. Potential applications include story-driven video creation, character-centric content generation, and controllable long-form visual synthesis. At the same time, stronger subject-consistent controllability may increase the risk of generating misleading personalized videos or manipulating visual narratives without the consent of depicted individuals. Practical deployment should therefore carefully consider the safety, privacy, and authorization of reference images, prompts, and generated videos, particularly when human subjects are involved.

\section{Limitations and Future Work}

Although \texttt{CondiShot} improves subject-consistent multi-shot video generation, several limitations remain. First, its performance is still bounded by the capability of the frozen autoregressive video generator. When the generator fails to synthesize complex human-object interactions, detailed facial or clothing attributes, or large pose changes, condition selection alone cannot fully correct these generation errors. Second, test-time optimization requires multiple candidate generations for reward evaluation and therefore introduces additional computational cost. The method also relies on the accuracy of the MLLM-based evaluator; incorrect or ambiguous judgments may provide imperfect supervision, particularly for fine-grained identity or action differences.

Several directions could be explored in future work. More fine-grained condition decomposition may enable spatially precise selection of identity-preserving and prompt-conflicting visual cues. Modeling longer-range dependencies across multiple previous shots could further improve story-level coherence and identity stability. More efficient adaptation strategies, such as adaptive sampling or amortized selection, may reduce the computational cost of test-time optimization while preserving shot-specific controllability.

{
\footnotesize

}

\end{document}